\pdfoutput=1
\documentclass[conference]{IEEEtran}
\usepackage{times}

\usepackage[numbers]{natbib}
\usepackage{multicol}
\usepackage{amsmath,amssymb,bm}
\usepackage{graphicx}
\usepackage{xcolor}
\usepackage{caption}
\usepackage{booktabs}
\usepackage{tabularx}
\usepackage[bookmarks=true]{hyperref}
\hypersetup{
   pdfauthor={Bihui Yin, Jiayun Li, Kai Miao, Yilin Mo},
   pdftitle={Bridging the Near-Field Blind Spot: Phase-Selective Geometric Guidance for Dexterous VLAs},
   pdfsubject={arXiv Preprint},
   pdfkeywords={Dexterous Manipulation; Vision-Language-Action Models; Time-of-Flight Sensing; Near-Field Geometry}
}

\begin{document}

\title{Bridging the Near-Field Blind Spot: Phase-Selective Geometric Guidance for Dexterous VLAs}

\author{%
\IEEEauthorblockN{%
Bihui Yin\textsuperscript{1,*},
Jiayun Li\textsuperscript{1,*},
Kai Miao\textsuperscript{2},
Yilin Mo\textsuperscript{1,\textdagger}}
\IEEEauthorblockA{%
\textsuperscript{1}Department of Automation, Tsinghua University \qquad
\textsuperscript{2}LingYu Robotics\\
{\small Email: \{yinbh25, lijiayun22\}@mails.tsinghua.edu.cn, miaokai@dexteleop.com, ylmo@tsinghua.edu.cn}\\
{\footnotesize \textsuperscript{*}Equal contribution. \qquad \textsuperscript{\textdagger}Corresponding author.}}}

\IEEEoverridecommandlockouts
\IEEEaftertitletext{%
  \centering
  \includegraphics[width=\textwidth]{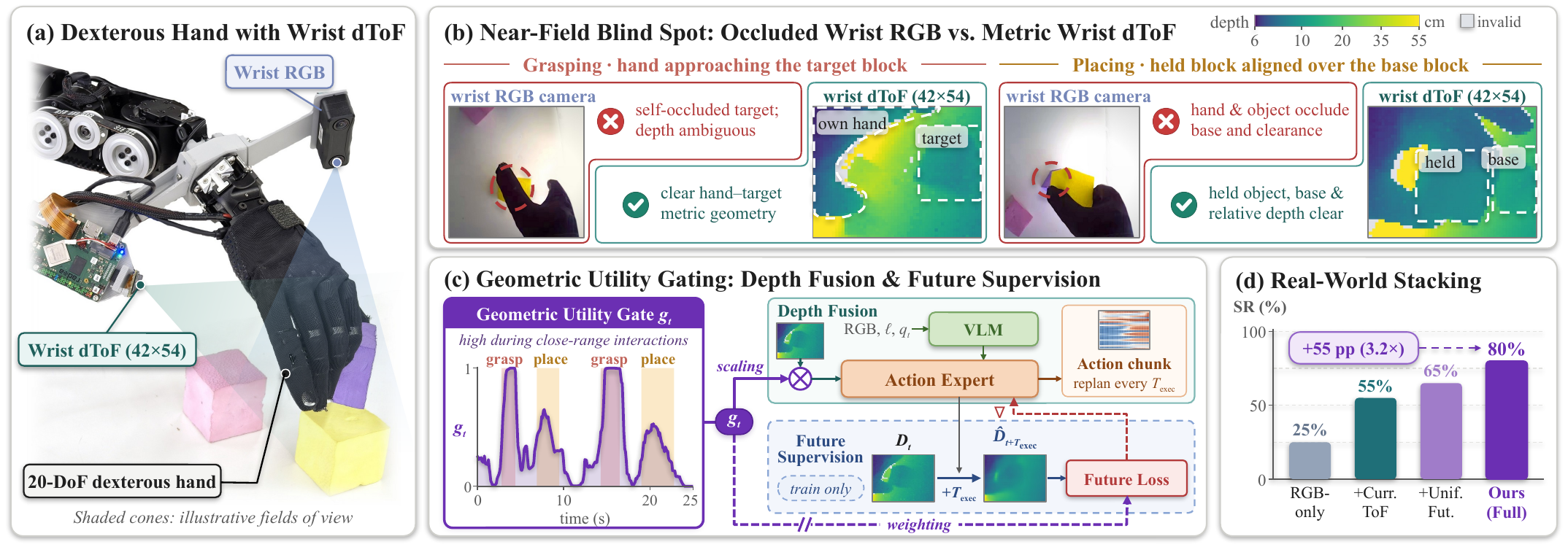}%
  \captionof{figure}{\textbf{Wrist-mounted dToF bridges the near-field blind spot of dexterous VLAs.} (a)~A 20-DoF hand carries wrist RGB and a $42{\times}54$ dToF sensor. (b)~Where wrist RGB suffers hand and object occlusion during grasping and placement, dToF resolves near-field metric depth. (c)~A learned Geometric Utility Gate $g_t$ selectively fuses geometry into the Action Expert at grasp/place phases, while a training-only future supervision branch predicts future depth $\widehat{D}_{t+T_{\mathrm{exec}}}$ under a loss weighted by $g_t$. (d)~In preliminary real-world three-block stacking ($n{=}20$), our method raises success from $25\%$ to $80\%$ ($3.2{\times}$).}\label{fig:teaser}}

\maketitle

\begin{abstract}
Fine-grained dexterous manipulation with Vision-Language-Action (VLA) policies requires precise near-field perception, but wrist RGB is scale-ambiguous and suffers end-effector occlusion.
We hypothesize that wrist-mounted direct Time-of-Flight (dToF) sensing can bridge this near-field geometric gap via metric depth, and that its control utility is not uniform but \emph{phase-dependent}, contributing more during close-range interactions than free-space motion.
Accordingly, we build a wrist-dToF VLA framework around a self-occlusion-aware \emph{Geometric Utility Gate} for phase-selective geometric guidance, coordinating both online depth fusion and training-time future supervision.
For fusion, we inject depth into the Action Expert via a gated, zero-initialized cross-attention residual, preserving the pretrained Vision-Language Model (VLM) interface.
For supervision, a training-only Generation Expert predicts depth after the executed action prefix under a gate-weighted loss, grounding actions in their geometric consequences.
We learn the gate in two steps: offline self-masked pretraining initializes a proximity prior, while joint policy training refines it toward phase-dependent geometric utility.
In preliminary real-world three-block stacking, our method raises success from 25.0\% (RGB-only $\bm{\pi}_{\mathbf{0.5}}$) to 80.0\%, outperforming current-only fusion (55.0\%) and uniform future supervision (65.0\%).
Trajectory analysis reveals higher gate activation during grasping and placement than idle and transport, consistent with our hypothesis.
Stage~2 will add ungated ablations, evaluate slot insertion and container opening--retrieval, and test generalization to unseen object sizes and table heights.
\end{abstract}

\IEEEpeerreviewmaketitle

\section{Introduction}
\label{sec:intro}

Pretrained Vision-Language-Action (VLA) policies~\citep{black2024pi0,black2025pi05} achieve strong semantic generalization across diverse robotic manipulation tasks.
Existing VLA systems typically rely on head-mounted or external cameras for global scene understanding and tactile sensors for post-contact feedback~\citep{fu2026decal}.
Yet the critical near-field phase relies mainly on wrist RGB observations~\citep{hsu2022vision,black2024pi0,pan2026worldtowrist}.
However, such observations lack metric depth and are scale-ambiguous, while large end-effectors such as dexterous hands frequently introduce self-occlusion.
Complementing wrist RGB with direct near-field geometric cues can therefore provide explicit spatial guidance for accurate alignment and reliable execution.
Motivated by this, we ask: how can we equip a pretrained dexterous VLA with actionable geometric guidance during post-training to bridge the near-field blind spot and improve closed-loop control?

A key prerequisite is acquiring reliable near-field geometry around the hand.
Prior work has explored several related directions: tactile sensing provides feedback only upon contact~\citep{fu2026decal}, while workspace 3D VLAs rely on scene-level 3D representations from distant views that remain coarse or occluded near the hand~\citep{qu2025spatialvla,li2025pointvla}, and virtual proximity methods require additional object-reconstruction and pose-tracking pipelines~\citep{bai2026proxidex}.
In contrast, a miniature wrist-mounted direct Time-of-Flight (dToF) sensor~\citep{sifferman2025tof,chang2026toftouch} directly measures local metric depth around the hand without RGB scale--depth ambiguity, providing a direct sensory basis for bridging this near-field blind spot.

However, acquiring near-field depth does not mean that uniform fusion is effective.
Unlike workspace 3D cues that provide broader scene context, wrist near-field geometry likely has \emph{phase-dependent utility}.
During close-range grasping and alignment, metric hand--object distance and clearance are critical for execution.
Conversely, during free-space motion and in-hand transport, near-field depth mainly captures task-irrelevant returns or hand self-occlusion, offering limited control value.
Therefore, instead of consuming near-field geometry uniformly over time, the policy should leverage it selectively across interaction phases.

Guided by this insight, we design a self-occlusion-aware \emph{Geometric Utility Gate} $g_t$ to integrate wrist-mounted dToF into a pretrained VLA for phase-selective geometric guidance (Fig.~\ref{fig:teaser}).
To preserve the pretrained Vision-Language Model (VLM) interface, we inject depth into the Action Expert via a zero-initialized cross-attention residual, while $g_t$ estimates each frame's geometric utility and scales this residual to favor close-range interactions.
Yet current-frame fusion alone does not supervise how arm and finger motions transform local geometry, motivating future depth prediction to ground actions in their geometric consequences.
Crucially, this geometric grounding should likewise be phase-selective rather than diluted by free-space motion. We therefore reuse $g_t$ to weight the loss of a training-only Generation Expert that predicts future depth after the executed action prefix, shaping action representations solely via gradients.
To prevent collapse and false hand triggers, we pretrain the gate offline as a self-masked proximity prior and jointly refine it with the policy toward phase-dependent geometric utility.

\noindent\textbf{Hypotheses.}
Our main hypothesis is that \emph{wrist-mounted dToF can bridge the near-field geometric gap of RGB-based dexterous VLAs, and its control utility is phase-dependent, contributing more during close-range interactions than free-space motion.}
To understand how this near-field depth can be best leveraged, we formulate three core hypotheses:
\begin{IEEEdescription}[\IEEEsetlabelwidth{\textbf{H3}}\IEEEnolabelindentfactortrue\setlength{\IEEElabelindent}{0pt}]
    \item[\textbf{H1}] \textbf{(Phase-selective fusion)} Considering wrist dToF's hypothesized phase-dependent utility, selectively injecting it with a self-occlusion-aware Geometric Utility Gate should outperform both RGB-only policies and ungated fusion.
    \item[\textbf{H2}] \textbf{(Phase-selective future supervision)} Beyond current-frame fusion, using the Geometric Utility Gate to weight future depth supervision should focus geometric grounding on close-range interactions and outperform both current-only fusion and uniform supervision.
    \item[\textbf{H3}] \textbf{(Geometric generalization)} As wrist dToF directly measures metric depth without RGB scale--depth ambiguity, leveraging this metric geometry should enable stronger out-of-distribution geometric generalization than RGB-only policies across unseen object sizes and table heights.
\end{IEEEdescription}

We instantiate our framework on $\pi_{0.5}$~\citep{black2025pi05} and conduct preliminary real-world three-block stacking on a 7-DoF arm with a 20-DoF dexterous hand.
Our full method raises success from $25.0\%$ (RGB-only) to $80.0\%$ and $60\text{\,s}$ completion from $5.0\%$ to $60.0\%$, outperforming current-only fusion and uniform future supervision.
Gate-trajectory analysis indicates that joint training focuses activation on grasp and placement while suppressing idle hand triggers and transport returns, consistent with phase-dependent utility.
These Stage~1 results offer initial support for our main hypothesis, H1, and H2 on a single task. In Stage~2, we will add fuller ablations, extend H1 and H2 to two new tasks (slot insertion and container opening--retrieval), and test H3 across unseen sizes and heights (Sec.~\ref{sec:experiments}).

\section{Related Work}
\label{sec:related}

\noindent\textbf{Near-Field Sensing for Dexterous Manipulation.}
Tactile sensing acts primarily after contact~\citep{yin2023rotating,fu2026decal}, whereas the moments just before contact need near-field proximity sensing~\citep{hsiao2009reactive,navarro2022proximity}.
ProxiDex~\citep{bai2026proxidex} computes hand--object proximity from object reconstruction and real-time 6D pose tracking, requiring an additional perception pipeline.
As a lightweight alternative, miniature dToF sensors measure near-field metric depth directly, but prior work limits them to task-specific modules for detection~\citep{sifferman2025tof}, grasp evaluation~\citep{dufrene2026tofgrasp}, or gripper control~\citep{chang2026toftouch}, rather than end-to-end manipulation policies.
We instead feed wrist-mounted dToF depth into a pretrained dexterous VLA via our Geometric Utility Gate for near-field geometric guidance.

\noindent\textbf{Geometry in Pretrained VLAs.}
3D VLAs add workspace geometry via Ego3D encodings~\citep{qu2025spatialvla}, point clouds~\citep{li2025pointvla,liu2026lift3dvla}, or auxiliary depth targets~\citep{li2026qdepthvla,song2026geobridgevla}.
Yet naive modality fine-tuning often ignores the new input~\citep{jones2025fuse} or degrades pretrained representations~\citep{driess2025knowledge}.
To preserve them, prior work uses selective block injection~\citep{li2025pointvla}, 2D--3D positional alignment~\citep{liu2026lift3dvla}, or gated depth residuals on visual tokens~\citep{song2026geobridgevla}.
However, workspace geometry stays informative throughout an episode, whereas wrist dToF likely exhibits phase-dependent utility, contributing most during close-range interactions.
We therefore scale its injection with the Geometric Utility Gate, enabling phase-selective geometry fusion.

\noindent\textbf{Future Prediction as Policy Supervision.}
Predicting future observations helps manipulation policies anticipate physical outcomes, but online future-conditioned policies such as World-to-Wrist~\citep{pan2026worldtowrist} add inference overhead.
Training-only methods avoid deployment cost: FLARE~\citep{zheng2025flare} and Fast-WAM~\citep{yuan2026fastwam} align shared representations with future visual latents, whereas ForeAct3D~\citep{tao2026foreact3d} and Forward Dynamics Models (FDM)~\citep{ma2026fdm} use asymmetric, action-conditioned future prediction to shape policy features solely through training gradients.
Building on FDM's design, we directly predict metric wrist dToF maps rather than image latents and weight the loss by the Geometric Utility Gate, aligning supervision with its phase-dependent utility.

\section{Method}
\label{sec:method}

\begin{figure*}[t]
\centering
\includegraphics[width=\textwidth]{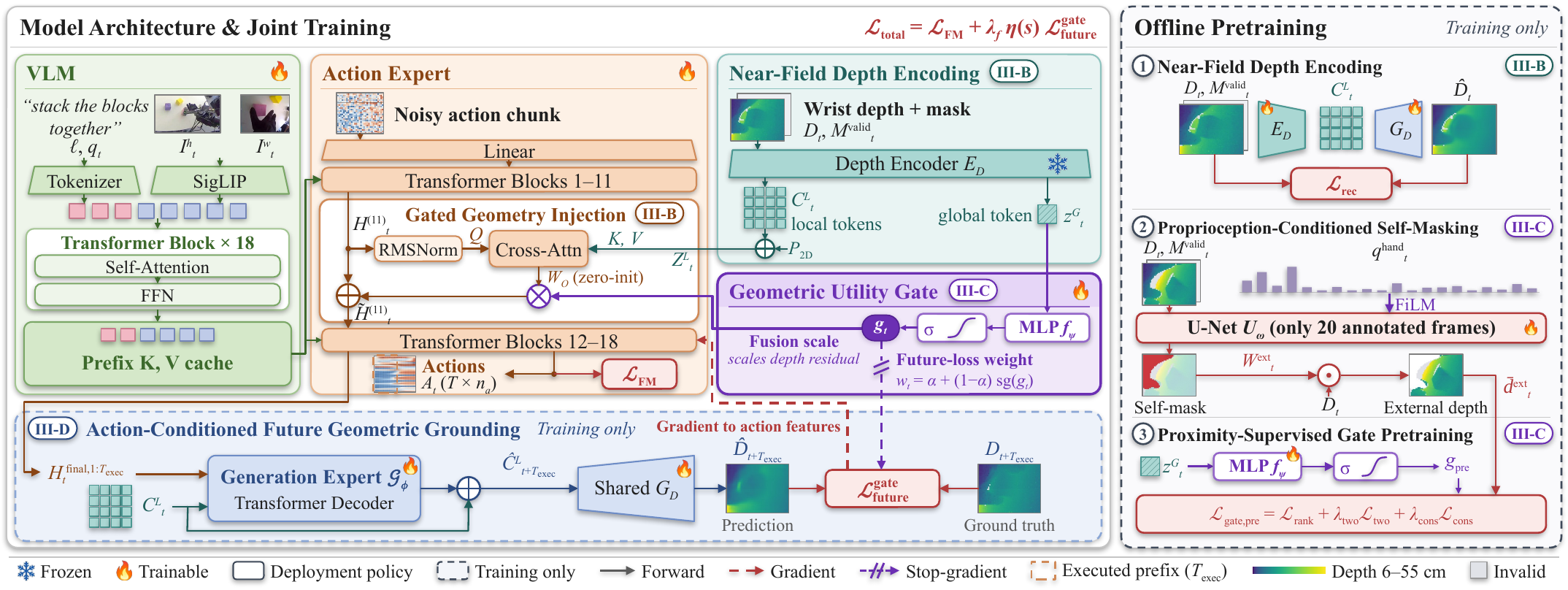}
\caption{\textbf{Framework overview.} \emph{Left (Model Architecture \& Joint Training):} solid cards form the deployment policy---a frozen encoder maps wrist dToF into local and global tokens, injecting local geometry after Action Expert block~11 via a zero-initialized cross-attention residual scaled by the Geometric Utility Gate (Sec.~\ref{subsec:phase2_joint}--\ref{subsec:phase1_pretrain}). Below, a Generation Expert predicts future depth after the executed action prefix, shaping action features via gradients weighted by the same detached gate (Sec.~\ref{subsec:future_grounding}). \emph{Right (Offline Pretraining):} the depth autoencoder pretrains via reconstruction (Sec.~\ref{subsec:phase2_joint}), and a proprioception-conditioned U-Net masks hand self-occlusion to initialize a proximity prior refined jointly on the left (Sec.~\ref{subsec:phase1_pretrain}). Dashed modules are omitted at deployment.}
\label{fig:pipeline}
\end{figure*}

\subsection{Framework Overview}
\label{subsec:architecture}

At each control step $t$, the policy observes $o_t = (I_t^h, I_t^w, \ell, q_t, D_t, M_t^{\mathrm{valid}})$, comprising head and wrist RGB images $(I_t^h, I_t^w)$, a language instruction $\ell$, proprioception $q_t = [q_t^{\mathrm{arm}}, q_t^{\mathrm{hand}}] \in \mathbb{R}^{27}$ (7-DoF arm and 20-DoF hand joint angles), and a metric depth map $D_t \in \mathbb{R}^{42 \times 54}$ over grid $\Omega$ with pixel validity mask $M_t^{\mathrm{valid}} \in \{0,1\}^{42 \times 54}$.
Our method builds on the pretrained $\pi_{0.5}$ VLA~\citep{black2025pi05}: its VLM encodes the RGB, language, and proprioceptive inputs, and its flow-matching Action Expert generates an action chunk $A_t = a_{t:t+T-1} \in \mathbb{R}^{T \times n_a}$, where $n_a$ is the action dimension and $T$ is the chunk length. At deployment, only the first $T_{\mathrm{exec}}$ actions of each chunk are executed before replanning. Leaving the VLM interface unchanged and motivated by wrist dToF's hypothesized phase-dependent utility, we build Geometric Utility Gating around the Action Expert to coordinate both fusion and future supervision (Eqs.~\eqref{eq:gated_residual} and~\eqref{eq:gate_weight}; Fig.~\ref{fig:pipeline}).

The deployment-time forward pathway begins with Near-Field Depth Encoding, where $E_D$ converts $D_t$ and $M_t^{\mathrm{valid}}$ into local geometry tokens $C_t^L$ and a global token $z_t^G$. Gated Geometry Injection via Cross-Attention injects $C_t^L$ into the Action Expert through a cross-attention residual, while the Self-Occlusion-Aware Geometric Utility Gate uses $f_\psi$ to map $z_t^G$ to $g_t \in (0,1)$, scaling this residual to generate $A_t$.

For training, we first pretrain $E_D$ with a depth decoder $G_D$ by reconstructing the input depth.
We then perform Proximity-Supervised Gate Pretraining for $f_\psi$ using external-proximity labels obtained through Proprioception-Conditioned Self-Masking.
During joint training, only $E_D$ stays frozen and self-masking is dropped; all other parameters (VLM, Action Expert, fusion, $f_\psi$, future branch) train jointly under Eq.~\eqref{eq:total_loss}. Action-Conditioned Future Geometric Grounding employs a training-only Generation Expert that reads action features and $C_t^L$, with the shared $G_D$ decoding its output into $\widehat{D}_{t+T_{\mathrm{exec}}}$. The future loss, weighted by the Geometric Utility Gate $g_t$, shapes the Action Expert only through gradients.
At deployment, both the self-mask network and the future-prediction branch are absent, leaving a single-pass policy composed of depth encoding, gated geometry injection, and action generation.

\subsection{Near-Field Depth Encoding and Gated Injection}
\label{subsec:phase2_joint}

We first describe how the depth encoder learns local and global dToF tokens, then introduce the gated cross-attention residual injecting local tokens into the Action Expert.

\noindent\textbf{Near-Field Depth Encoding.}
To preserve local 2D structure on the $42 \times 54$ dToF grid, $E_D$ encodes stacked $(D_t, M_t^{\mathrm{valid}})$ with a four-layer CNN. From its feature map, validity-weighted $4 \times 4$ area pooling produces $N_L = 16$ local tokens $C_t^L \in \mathbb{R}^{N_L \times d_g}$ ($d_g = 256$), and validity-weighted global average pooling yields the global token $z_t^G \in \mathbb{R}^{d_g}$:
\begin{equation}
    \left(C_t^L,\; z_t^G\right) = E_D\!\left(D_t,\; M_t^{\mathrm{valid}}\right).
    \label{eq:depth_encoder}
\end{equation}

To ground the local tokens in metric geometry, we pretrain $E_D$ with a lightweight bilinear-convolutional decoder $G_D$ by reconstructing $\widehat{D}_t = G_D(C_t^L)$:
\begin{equation}
    \mathcal{L}_{\mathrm{rec}} = \frac{\sum_{p \in \Omega} M_t^{\mathrm{valid}}(p)\, \rho_\delta\!\left(\widehat{D}_t(p) - D_t(p)\right)}{\max\!\left(\sum_{p \in \Omega} M_t^{\mathrm{valid}}(p),\, 1\right)},
    \label{eq:ae_recon}
\end{equation}
where $\rho_\delta$ is the Huber function with threshold $\delta$.
Without skip connections, $G_D$ must reconstruct the depth map from $C_t^L$ alone. During policy training, we freeze $E_D$ and reuse $G_D$ for future depth prediction.

\noindent\textbf{Gated Geometry Injection via Cross-Attention.}
To preserve $\pi_{0.5}$'s VLM interface, we keep its prefix and KV cache free of dToF inputs while still fine-tuning the VLM jointly. Local geometry is instead injected into the 18-layer Action Expert after block $l^* = 11$ (via preliminary sensitivity probing).
Let $d_a$ denote the Action Expert hidden dimension. Given block-$11$ action tokens $H_t^{(11)} \in \mathbb{R}^{T \times d_a}$ and $Z_t^L = C_t^L + P_{\mathrm{2D}}$, the local geometry tokens with fixed 2D sinusoidal positional embeddings, we fuse $Z_t^L$ into $H_t^{(11)}$ via a gated cross-attention residual scaled by the Geometric Utility Gate $g_t$ (Sec.~\ref{subsec:phase1_pretrain}):
\begin{equation}
    \widetilde{H}_t^{(11)} = H_t^{(11)} + g_t\, W_O \operatorname{CrossAttn}\!\bigl(H_t^{(11)},\; Z_t^L\bigr),
    \label{eq:gated_residual}
\end{equation}
where $\operatorname{CrossAttn}$ uses RMS-normalized queries from $H_t^{(11)}$ and keys/values from $Z_t^L$, and the output projection $W_O$ is zero-initialized so fine-tuning starts from $\pi_{0.5}$.
Blocks $L_{12}\text{--}L_{18}$ map $\widetilde{H}_t^{(11)}$ to final action states $H_t^{\mathrm{final}} \in \mathbb{R}^{T \times d_a}$ for flow-velocity prediction and future grounding (Sec.~\ref{subsec:future_grounding}).

\subsection{Self-Occlusion-Aware Geometric Utility Gate}
\label{subsec:phase1_pretrain}

Given wrist dToF's hypothesized phase-dependent utility, the Geometric Utility Gate $g_t$ modulates fusion strength over time, complementing spatial selection in cross-attention, and is reused for future supervision (Sec.~\ref{subsec:future_grounding}).
The Geometric Utility Gate is parameterized as a two-layer MLP $f_\psi$ that maps the global token $z_t^G$ to a continuous scalar:
\begin{equation}
    g_t = \sigma\!\left(f_\psi(z_t^G)\right) \in (0, 1).
    \label{eq:gate_prior}
\end{equation}
However, because $W_O$ in Eq.~\eqref{eq:gated_residual} is zero-initialized, training $f_\psi$ with the VLA alone provides no initial gradient and only an indirect signal through the action loss thereafter, making the gate prone to collapse or under-training.
We therefore learn $f_\psi$ in two steps: offline pretraining establishes an external proximity prior, which joint policy training refines toward phase-dependent geometric utility.
Obtaining this prior requires a proximity label that excludes the robot's own hand, which we construct next.

\noindent\textbf{Proprioception-Conditioned Self-Masking.}
Mean depth over a dToF frame is a natural proximity label for pretraining $f_\psi$, but the wrist-mounted sensor also sees the robot's own hand, whose articulation shifts the mean even when the object distance is unchanged.
We therefore learn a self-mask network to filter out the hand, conditioned on the hand joint angles $q_t^{\mathrm{hand}} \in \mathbb{R}^{20}$, since the hand's footprint in the depth map is strongly tied to its current joint state.
The network is instantiated as a compact U-Net $U_\omega(D_t, M_t^{\mathrm{valid}}, q_t^{\mathrm{hand}})$ whose convolutional blocks are modulated by $q_t^{\mathrm{hand}}$ through feature-wise linear modulation (FiLM)~\citep{perez2018film}. Trained on only $20$ annotated frames, it outputs pixel-wise self-occlusion probabilities $\widehat{P}_t^{\mathrm{self}} \in [0, 1]^{42 \times 54}$.
Defining soft external visibility weights $W_t^{\mathrm{ext}} = M_t^{\mathrm{valid}} \odot \bigl(1 - \widehat{P}_t^{\mathrm{self}}\bigr)$, we average depth over the pixels the hand does not occlude:
\begin{equation}
    \bar{d}_t^{\mathrm{ext}} = \frac{\sum_{p \in \Omega} W_t^{\mathrm{ext}}(p)\, D_t(p)}{\sum_{p \in \Omega} W_t^{\mathrm{ext}}(p) + \epsilon},
    \label{eq:ext_depth}
\end{equation}
with small $\epsilon > 0$. Note that $U_\omega$ is used only offline to generate $\bar{d}_t^{\mathrm{ext}}$ and is not needed during policy training or deployment.

\noindent\textbf{Proximity-Supervised Gate Pretraining.}
We pretrain $f_\psi$ using the filtered external depth $\bar{d}_t^{\mathrm{ext}}$ (Eq.~\eqref{eq:ext_depth}) as supervision.
Over the eligible set $\mathcal{E}$ of frames with sufficient valid external pixels, the training objective combines three terms:
(i) \emph{Relative proximity ranking}: for pairs $\mathcal{P} = \{(i, j) \in \mathcal{E} \times \mathcal{E} : \bar{d}_j^{\mathrm{ext}} - \bar{d}_i^{\mathrm{ext}} \ge \delta_d\}$ with depth threshold $\delta_d > 0$, the closer frame $i$ must receive a larger gate than $j$ by a margin $m > 0$:
\begin{equation}
    \mathcal{L}_{\mathrm{rank}} = \frac{1}{\max(|\mathcal{P}|, 1)} \sum_{(i,j) \in \mathcal{P}} \max\!\left(0,\; m - (g_i - g_j)\right);
    \label{eq:gate_rank}
\end{equation}
(ii) \emph{Two-sided boundary anchoring}: to calibrate absolute scale, we anchor the nearest and farthest depth quantiles ($\mathcal{E}_{\mathrm{near}}, \mathcal{E}_{\mathrm{far}} \subset \mathcal{E}$) to $1$ and $0$, respectively, with binary cross-entropy $\ell_{\mathrm{bce}}$, leaving intermediate frames unconstrained:
\begin{equation}
    \mathcal{L}_{\mathrm{two}} = \frac{1}{2|\mathcal{E}_{\mathrm{near}}|} \sum_{i \in \mathcal{E}_{\mathrm{near}}} \ell_{\mathrm{bce}}(g_i, 1) + \frac{1}{2|\mathcal{E}_{\mathrm{far}}|} \sum_{j \in \mathcal{E}_{\mathrm{far}}} \ell_{\mathrm{bce}}(g_j, 0);
    \label{eq:gate_two}
\end{equation}
and (iii) \emph{Perturbation consistency} $\mathcal{L}_{\mathrm{cons}} = \frac{1}{|\mathcal{E}|}\sum_{i \in \mathcal{E}} (g_i - \tilde{g}_i)^2$, where $\tilde{g}_i$ is predicted under small Gaussian depth noise and random patch dropout.
Combining all three gives $\mathcal{L}_{\mathrm{gate,pre}} = \mathcal{L}_{\mathrm{rank}} + \lambda_{\mathrm{two}}\mathcal{L}_{\mathrm{two}} + \lambda_{\mathrm{cons}}\mathcal{L}_{\mathrm{cons}}$ with weights $\lambda_{\mathrm{two}}, \lambda_{\mathrm{cons}} > 0$.
Because $U_\omega$ is coarse and external depth cannot distinguish hand--target approach from a held object in mid-air, pretrained $f_\psi$ serves as a proximity prior $g_{\mathrm{pre}}$ refined jointly into phase-dependent geometric utility.

\subsection{Action-Conditioned Future Geometric Grounding}
\label{subsec:future_grounding}

Current-depth fusion (Sec.~\ref{subsec:phase2_joint}--\ref{subsec:phase1_pretrain}) does not supervise how actions alter geometry. We therefore predict the future depth map $\widehat{D}_{t+T_{\mathrm{exec}}}$ from $H_t^{\mathrm{final}, 1:T_{\mathrm{exec}}}$ and $C_t^L$ under a loss weighted by the same Geometric Utility Gate $g_t$, grounding action features in close-range changes.

\noindent\textbf{Full-Frame Future Depth Prediction.}
The low resolution of the $42 \times 54$ depth map makes direct full-frame prediction practical, allowing us to supervise metric depth over the entire map rather than an abstract latent representation.

During flow-matching training, the Generation Expert $\mathcal{G}_{\phi}$ conditions a lightweight Transformer decoder on the current local geometry tokens $C_t^L$ and the executed-prefix action features $H_t^{\mathrm{final}, 1:T_{\mathrm{exec}}}$, predicting a residual update to $C_t^L$ rather than constructing the future representation from scratch:
\begin{equation}
    \widehat{C}_{t+T_{\mathrm{exec}}}^L = C_t^L + \mathcal{G}_{\phi}\!\bigl(H_t^{\mathrm{final}, 1:T_{\mathrm{exec}}},\; C_t^L\bigr),
    \label{eq:future_decode}
\end{equation}
which the shared decoder $G_D$ maps to a future metric depth map $\widehat{D}_{t+T_{\mathrm{exec}}} = G_D(\widehat{C}_{t+T_{\mathrm{exec}}}^L)$.

\noindent\textbf{Asymmetric Gate-Weighted Supervision.}
On samples with valid future targets, we supervise $\widehat{D}_{t+T_{\mathrm{exec}}}$ against $D_{t+T_{\mathrm{exec}}}$ using the valid-pixel normalized Huber loss from Eq.~\eqref{eq:ae_recon}, denoted $\mathcal{L}_{\mathrm{depth},t}$.
Given wrist dToF's phase-dependent utility, we reuse the Geometric Utility Gate $g_t$ to weight each sample:
\begin{equation}
    w_t = \alpha + (1 - \alpha)\operatorname{sg}\!\left(g_t\right),
    \label{eq:gate_weight}
\end{equation}
where the minimum weight $\alpha \in (0, 1]$ preserves supervision when $g_t$ is small, and the stop-gradient $\operatorname{sg}(\cdot)$ blocks gradients through $w_t$ so that $f_\psi$ cannot down-weight hard frames.
Across a mini-batch $\mathcal{B}$ of valid samples, batch-mean normalization of $w_t$ yields $\widetilde{w}_t$ and $\mathcal{L}_{\mathrm{future}}^{\mathrm{gate}} = \frac{1}{|\mathcal{B}|}\sum_{t \in \mathcal{B}}\widetilde{w}_t\mathcal{L}_{\mathrm{depth},t}$, giving the joint objective at step $s$:
\begin{equation}
    \mathcal{L}_{\mathrm{total}}(s) = \mathcal{L}_{\mathrm{FM}} + \lambda_f \eta(s)\, \mathcal{L}_{\mathrm{future}}^{\mathrm{gate}},
    \label{eq:total_loss}
\end{equation}
where $\mathcal{L}_{\mathrm{FM}}$ is the $\pi_{0.5}$ flow-matching loss.

Following the asymmetric design of FDM~\citep{ma2026fdm}, $\widehat{D}_{t+T_{\mathrm{exec}}}$ is never fed back into the action pathway.
It shapes the Action Expert (and upstream trainable modules) solely via gradients into $H_t^{\mathrm{final}, 1:T_{\mathrm{exec}}}$, and both $\mathcal{G}_\phi$ and $G_D$ are omitted at deployment.
To avoid perturbing the pretrained policy before the predictor converges, we first detach $H_t^{\mathrm{final}, 1:T_{\mathrm{exec}}}$ with $\eta(s)=1$ for $S_{\mathrm{warm}}$ steps so the future loss updates only $\mathcal{G}_\phi$ and $G_D$. We then enable gradients to the Action Expert while linearly ramping $\eta(s)$ from $0$ to $1$ over $S_{\mathrm{ramp}}$ steps.

\section{Experiments}
\label{sec:experiments}

Our evaluation is organized around our main hypothesis, H1, H2, and H3 (Sec.~\ref{sec:intro}).
Below, we present completed Stage~1 evidence on block stacking, followed by our planned Stage~2 evaluation across additional tasks, ablations, and H3.

\label{subsec:exp_setup}

\noindent\textbf{Stage~1 Setup.}
The policy controls a 7-DoF arm with a 20-DoF dexterous hand using the head/wrist RGB and wrist dToF observations in Sec.~\ref{subsec:architecture}.
Each predicted action chunk ($T = 30$) executes $T_{\mathrm{exec}} = 16$ actions before replanning.
In this preliminary real-world study we evaluate a single task, \emph{Three-Block Tower Stacking}: the robot stacks two tabletop blocks onto a base block within $180\text{\,s}$, passing four cumulative milestones (\emph{Grasp~\#1}, \emph{Place~\#1}, \emph{Grasp~\#2}, \emph{Place~\#2}; G/P).
Each policy undergoes $20$ matched trials; we report stage-wise success, full-task success rate (SR, i.e., P\#2), progress success rate (PSR), defined as the average fraction of the four milestones reached per trial, success within $60\text{\,s}$ (SR@60s), and mean completion time of successful trials.

We compare four variants in a progressive ablation:
(1)~RGB-only ($\pi_{0.5}$);
(2)~+ Current dToF, adding the gated cross-attention residual with the Geometric Utility Gate $f_\psi$ initialized by offline self-masked pretraining;
(3)~+ Uniform Future, adding uniform ($\alpha{=}1$) future depth supervision; and
(4)~Ours (Full), using gate-weighted ($\alpha{=}0.5$) future supervision.
All four fine-tune $\pi_{0.5}$~\citep{black2025pi05} on $300$ demonstrations for $30$k steps; in~(2)--(4), only $E_D$ stays frozen while $f_\psi$, fusion, and $\pi_{0.5}$ (plus $\mathcal{G}_\phi, G_D$ in~(3)--(4)) train jointly.

\begin{table}[t]
\centering
\caption{\textbf{Real-world 3-block dexterous stacking} ($n=20$ trials/policy). All reach $100\%$ on G\#1 (G/P: grasp/place; SR: P\#2; SR@60s: $\le 60\text{\,s}$); metrics in \%, Time\,(s) over successful trials.}
\label{tab:real_stack3}
\footnotesize
\setlength{\tabcolsep}{1.2pt}
\begin{tabularx}{\columnwidth}{@{}l*{6}{>{\centering\arraybackslash}X}@{}}
\toprule
\textbf{Policy} & \textbf{P\#1} & \textbf{G\#2} & \textbf{SR} & \textbf{PSR} & \textbf{SR@60s} & \textbf{Time\,(s)} \\
\midrule
RGB-only ($\pi_{0.5}$) & 60.0 & 45.0 & 25.0 & 57.5 & 5.0 & 85.6 \\
+ Current dToF & 90.0 & 75.0 & 55.0 & 80.0 & 30.0 & 75.4 \\
+ Uniform Future & 85.0 & 75.0 & 65.0 & 81.2 & 30.0 & 80.2 \\
\textbf{Ours (Full)} & \textbf{100.0} & \textbf{95.0} & \textbf{80.0} & \textbf{93.8} & \textbf{60.0} & \textbf{57.8} \\
\bottomrule
\end{tabularx}
\end{table}

\begin{figure}[t]
\centering
\includegraphics[width=\columnwidth]{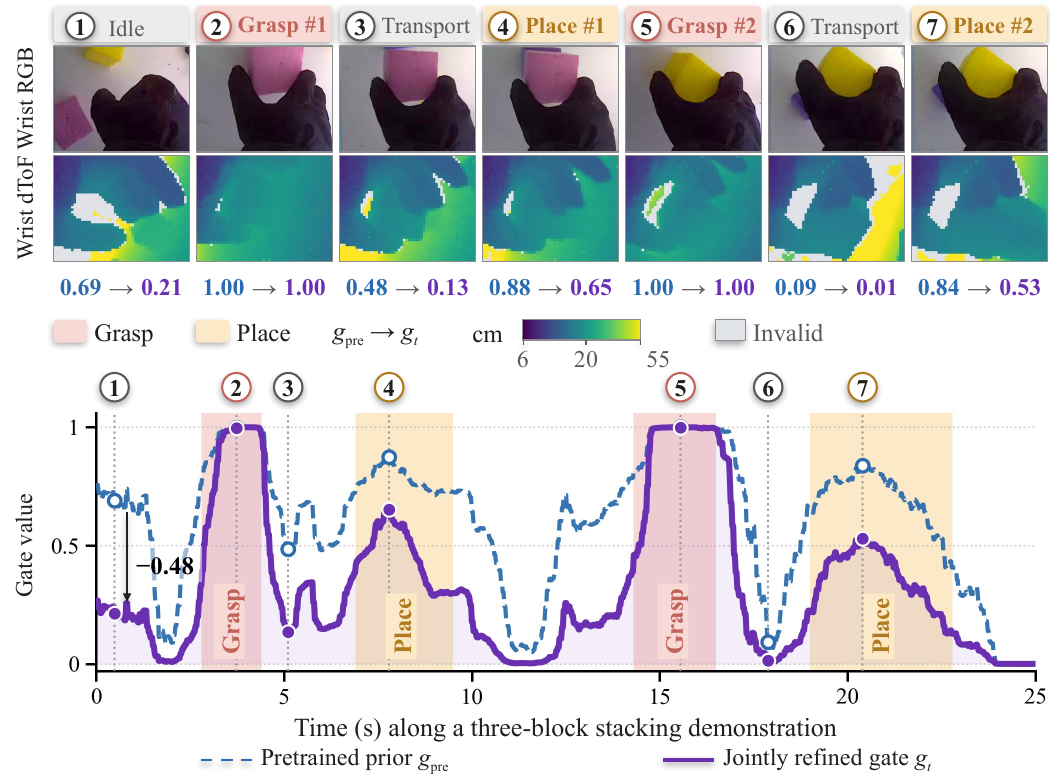}
\caption{\textbf{Phase-selective gate refinement.} Gate evolution along a stacking trajectory. Keyframes: wrist RGB and native $42 \times 54$ dToF depth (gray: invalid), annotated with $g_{\mathrm{pre}} \to g_t$. Dashed: self-mask pretrained prior $g_{\mathrm{pre}}$. Solid: jointly refined gate $g_t$.}
\label{fig:gate_traj}
\end{figure}

\label{subsec:real_results}

\noindent\textbf{Stage~1 Results (Main Hypothesis, H1, H2).}
In Table~\ref{tab:real_stack3}, gated current dToF fusion raises SR from $25.0\%$ to $55.0\%$, and gate-weighted future grounding lifts our full model to $80.0\%$, leading every metric.
It also raises $60\text{\,s}$ completion from $5.0\%$ to $60.0\%$: while baselines often missed the first grasp or release and retried repeatedly, ours typically stacked each block in one go, reflecting finer grasp and placement accuracy.
These gains offer initial support for our main hypothesis, H1 (against RGB-only, with ungated fusion left to Stage~2), and H2.
Comparing the last two rows of Table~\ref{tab:real_stack3} further supports H2's phase-selective supervision, as uniform future supervision ($\alpha = 1$) brings only modest gains over current-only fusion.
Reflecting phase-dependent utility, transit frames likely dilute the unweighted loss, whereas the Geometric Utility Gate focuses it on grasping and placing (Fig.~\ref{fig:gate_traj}).

\label{subsec:gate_analysis}

\noindent\textbf{Gate Trajectory Analysis (H1).}
In Fig.~\ref{fig:gate_traj}, joint training refines the proximity prior (dashed blue) into a phase-selective gate (solid purple) conditioned solely on $z_t^G$: it stays high at grasp and placement, while suppressing hand-induced idle triggers ($0.69 \to 0.21$) and in-hand transport returns ($0.48 \to 0.13$). Thus, joint fine-tuning transforms this coarse proximity prior into phase-dependent geometric utility focused on close-range interactions, consistent with our hypothesis.

\label{subsec:stage2_plan}

\noindent\textbf{Stage~2 Plan.}
In Stage~2, we will add two finer-grained tasks beyond stacking: (i)~\emph{slot insertion} (e.g., inserting differently sized cylinders into matching slots), requiring precise alignment; and (ii)~long-horizon \emph{container opening and retrieval} (e.g., opening a box or drawer, extracting an item from inside, and placing it into a basket), combining articulated opening with occluded grasping.
For H1, we will further validate phase-selective fusion on these tasks and run fuller ablations (e.g., ungated fusion), predicting gains over both RGB-only and ungated baselines.
For H2, we will repeat the current-only, uniform-future, and gate-weighted-future comparisons across the new tasks with further ablations, expecting gate-weighted future grounding to remain strongest.
For H3, we will evaluate unseen object sizes and table heights (including held-out size--height combinations), expecting our wrist-dToF policy to achieve stronger geometric generalization than RGB-only baselines.
Together, these multi-task, ablation, and out-of-distribution evaluations will directly test our main hypothesis on bridging the near-field geometric gap and its phase-dependent utility.

\section{Discussion and Conclusion}
\label{sec:conclusion}

\noindent\textbf{Limitations.}
Our wrist dToF sensor has low spatial resolution ($42{\times}54$), which may miss fine geometric details, and its sensing degrades on specular or transparent surfaces. Moreover, unlike tactile or force sensors, it provides purely geometric cues rather than direct contact feedback.

\noindent\textbf{Conclusion.}
We presented a wrist-dToF VLA framework built on the Geometric Utility Gate to align geometry fusion and future depth supervision with wrist dToF's hypothesized phase-dependent utility.
In preliminary real-world block stacking, it raises success from $25.0\%$ to $80.0\%$ and $60\text{\,s}$ completion from $5.0\%$ to $60.0\%$ with no online generation or self-masking overhead, demonstrating a lightweight path to phase-selective geometric guidance for pretrained dexterous VLAs.

\bibliographystyle{plainnat}
\bibliography{references}

\begin{thebibliography}{24}
\providecommand{\natexlab}[1]{#1}
\providecommand{\url}[1]{\texttt{#1}}
\expandafter\ifx\csname urlstyle\endcsname\relax
  \providecommand{\doi}[1]{doi: #1}\else
  \providecommand{\doi}{doi: \begingroup \urlstyle{rm}\Url}\fi

\bibitem[Bai et~al.(2026)Bai, Zheng, Mao, et~al.]{bai2026proxidex}
Yushan Bai, Boyu Zheng, Zhiyang Mao, et~al.
\newblock \href{https://arxiv.org/abs/2609.16586}{ProxiDex: Learning
  Dynamics-Guided Proximity Policy for Dexterous Manipulation}.
\newblock In \emph{Proc. Conf. Robot Learning (CoRL)}, 2026.

\bibitem[Black et~al.(2025{\natexlab{a}})Black, Brown, Darpinian,
  et~al.]{black2025pi05}
Kevin Black, Noah Brown, James Darpinian, et~al.
\newblock \href{https://proceedings.mlr.press/v305/black25a.html}{$\pi_{0.5}$:
  A Vision-Language-Action Model with Open-World Generalization}.
\newblock In \emph{Proc. Conf. Robot Learning (CoRL)}, volume 305 of
  \emph{PMLR}, pages 17--40, 2025{\natexlab{a}}.

\bibitem[Black et~al.(2025{\natexlab{b}})Black, Brown, Driess,
  et~al.]{black2024pi0}
Kevin Black, Noah Brown, Danny Driess, et~al.
\newblock \href{https://arxiv.org/abs/2410.24164}{$\pi_0$: A
  Vision-Language-Action Flow Model for General Robot Control}.
\newblock In \emph{Proc. Robotics: Science and Systems (RSS)},
  2025{\natexlab{b}}.

\bibitem[Chang et~al.(2026)Chang, Aumann, He, et~al.]{chang2026toftouch}
Eric~T. Chang, Bianca Aumann, Zhanpeng He, et~al.
\newblock \href{https://arxiv.org/abs/2611.03489}{Exploring Proximity and
  Tactile Sensing for Robotic Manipulation}.
\newblock \emph{arXiv preprint arXiv:2611.03489}, 2026.

\bibitem[Driess et~al.(2025)Driess, Springenberg, Ichter,
  et~al.]{driess2025knowledge}
Danny Driess, Jost~Tobias Springenberg, Brian Ichter, et~al.
\newblock \href{https://arxiv.org/abs/2505.23705}{Knowledge Insulating
  Vision-Language-Action Models: Train Fast, Run Fast, Generalize Better}.
\newblock In \emph{Advances in Neural Information Processing Systems
  (NeurIPS)}, 2025.

\bibitem[DuFrene and Grimm(2026)]{dufrene2026tofgrasp}
Kyle DuFrene and Cindy Grimm.
\newblock \href{https://arxiv.org/abs/2605.05461}{Contact-Free Grasp Stability
  Prediction with In-Hand Time-of-Flight Sensors}.
\newblock \emph{arXiv preprint arXiv:2605.05461}, 2026.

\bibitem[{Escaida Navarro} et~al.(2022){Escaida Navarro},
  M{\"u}hlbacher-Karrer, Alagi, et~al.]{navarro2022proximity}
Stefan {Escaida Navarro}, Stephan M{\"u}hlbacher-Karrer, Hosam Alagi, et~al.
\newblock \href{https://arxiv.org/abs/2108.07206}{Proximity Perception in
  Human-Centered Robotics: A Survey on Sensing Systems and Applications}.
\newblock \emph{IEEE Transactions on Robotics}, 38\penalty0 (3):\penalty0
  1599--1620, 2022.

\bibitem[Fu et~al.(2026)Fu, Chen, Zhao, et~al.]{fu2026decal}
Yankai Fu, Ning Chen, Junkai Zhao, et~al.
\newblock \href{https://arxiv.org/abs/2609.09119}{DeCAL: Towards
  Physically-Grounded Dexterous Vision-Language-Action Models via Contact-Aware
  Latent Co-Imagination}.
\newblock In \emph{Proc. Conf. Robot Learning (CoRL)}, 2026.

\bibitem[Hsiao et~al.(2009)Hsiao, Nangeroni, Huber, Saxena, and
  Ng]{hsiao2009reactive}
Kaijen Hsiao, Paul Nangeroni, Manfred Huber, Ashutosh Saxena, and Andrew~Y. Ng.
\newblock \href{https://dblp.org/rec/conf/icra/HsiaoNHSN09}{Reactive Grasping
  Using Optical Proximity Sensors}.
\newblock In \emph{Proc. IEEE Int. Conf. Robotics and Automation (ICRA)}, pages
  2098--2105, 2009.

\bibitem[Hsu et~al.(2022)Hsu, Kim, Rafailov, Wu, and Finn]{hsu2022vision}
Kyle Hsu, Moo~Jin Kim, Rafael Rafailov, Jiajun Wu, and Chelsea Finn.
\newblock \href{https://arxiv.org/abs/2203.12677}{Vision-Based Manipulators
  Need to Also See from Their Hands}.
\newblock In \emph{Proc. Int. Conf. Learning Representations (ICLR)}, 2022.

\bibitem[Jones et~al.(2025)Jones, Mees, Sferrazza, Stachowicz, Abbeel, and
  Levine]{jones2025fuse}
Joshua Jones, Oier Mees, Carmelo Sferrazza, Kyle Stachowicz, Pieter Abbeel, and
  Sergey Levine.
\newblock \href{https://arxiv.org/abs/2501.04693}{Beyond Sight: Finetuning
  Generalist Robot Policies with Heterogeneous Sensors via Language Grounding}.
\newblock In \emph{Proc. IEEE Int. Conf. Robotics and Automation (ICRA)}, 2025.

\bibitem[Li et~al.(2026{\natexlab{a}})Li, Wen, Peng, Peng, and
  Zhu]{li2025pointvla}
Chengmeng Li, Junjie Wen, Yaxin Peng, Yan Peng, and Yichen Zhu.
\newblock \href{https://doi.org/10.1109/LRA.2026.3653303}{PointVLA: Injecting
  the 3D World into Vision-Language-Action Models}.
\newblock \emph{IEEE Robotics and Automation Letters}, 11\penalty0
  (3):\penalty0 2506--2513, 2026{\natexlab{a}}.

\bibitem[Li et~al.(2026{\natexlab{b}})Li, Chen, Zhou, and Li]{li2026qdepthvla}
Yixuan Li, Yuhui Chen, Mingcai Zhou, and Haoran Li.
\newblock \href{https://doi.org/10.65109/LJRK3716}{QDepth-VLA: Quantized Depth
  Prediction as Auxiliary Supervision for Vision-Language-Action Models}.
\newblock In \emph{Proc. Int. Conf. Autonomous Agents and Multiagent Systems
  (AAMAS)}, pages 2771--2780, 2026{\natexlab{b}}.

\bibitem[Liu et~al.(2026)Liu, Wuwu, Han, et~al.]{liu2026lift3dvla}
Jiaming Liu, Qingpo Wuwu, Nuowei Han, et~al.
\newblock \href{https://arxiv.org/abs/2607.06564}{Lift3D-VLA: Lifting VLA
  Models to 3D Geometry and Dynamics-Aware Manipulation}.
\newblock \emph{arXiv preprint arXiv:2607.06564}, 2026.

\bibitem[Ma et~al.(2026)Ma, Jiang, Zhang, et~al.]{ma2026fdm}
Zipei Ma, Junzhe Jiang, Jiahui Zhang, et~al.
\newblock \href{https://arxiv.org/abs/2610.13117}{Forward Dynamics Models}.
\newblock \emph{arXiv preprint arXiv:2610.13117}, 2026.

\bibitem[Pan et~al.(2026)Pan, Peng, Zhang, et~al.]{pan2026worldtowrist}
Yuhao Pan, Haosong Peng, Zhengshen Zhang, et~al.
\newblock \href{https://arxiv.org/abs/2608.05369}{World-to-Wrist:
  Task-Conditioned Future Wrist Modeling for Fine-Grained Robot Manipulation}.
\newblock \emph{arXiv preprint arXiv:2608.05369}, 2026.

\bibitem[Perez et~al.(2018)Perez, Strub, de~Vries, Dumoulin, and
  Courville]{perez2018film}
Ethan Perez, Florian Strub, Harm de~Vries, Vincent Dumoulin, and Aaron
  Courville.
\newblock \href{https://arxiv.org/abs/1709.07871}{FiLM: Visual Reasoning with a
  General Conditioning Layer}.
\newblock In \emph{Proceedings of the AAAI Conference on Artificial
  Intelligence}, 2018.

\bibitem[Qu et~al.(2025)Qu, Song, Chen, et~al.]{qu2025spatialvla}
Delin Qu, Haoming Song, Qizhi Chen, et~al.
\newblock \href{https://arxiv.org/abs/2501.15830}{SpatialVLA: Exploring Spatial
  Representations for Visual-Language-Action Model}.
\newblock In \emph{Proc. Robotics: Science and Systems (RSS)}, 2025.

\bibitem[Sifferman et~al.(2025)Sifferman, Gupta, and
  Gleicher]{sifferman2025tof}
Carter Sifferman, Mohit Gupta, and Michael Gleicher.
\newblock \href{https://arxiv.org/abs/2509.16122}{Efficient Detection of
  Objects Near a Robot Manipulator via Miniature Time-of-Flight Sensors}.
\newblock \emph{IEEE Robotics and Automation Letters}, 10\penalty0
  (11):\penalty0 11682--11689, 2025.

\bibitem[Song et~al.(2026)Song, Kim, Um, Han, Park, Cho, and
  Choi]{song2026geobridgevla}
Hyun Song, Kangmin Kim, Loren~Jinsoo Um, Minhui Han, Jaehyeok Park, Taewan Cho,
  and Andrew~Jaeyong Choi.
\newblock \href{https://arxiv.org/abs/2610.05026}{GeoBridge-VLA: Geometry-Aware
  Residual Adaptation for Vision-Language-Action Models}.
\newblock \emph{arXiv preprint arXiv:2610.05026}, 2026.

\bibitem[Tao et~al.(2026)Tao, Wang, Liu, Kompella, and Yan]{tao2026foreact3d}
Zhe Tao, Feiran Wang, Gaowen Liu, Ramana~Rao Kompella, and Yan Yan.
\newblock \href{https://arxiv.org/abs/2610.04607}{ForeAct3D: Policy-Grounded
  Future World Modeling for VLA Policies}.
\newblock \emph{arXiv preprint arXiv:2610.04607}, 2026.

\bibitem[Yin et~al.(2023)Yin, Huang, Qin, Chen, and Wang]{yin2023rotating}
Zhao-Heng Yin, Binghao Huang, Yuzhe Qin, Qifeng Chen, and Xiaolong Wang.
\newblock \href{https://arxiv.org/abs/2303.10880}{Rotating without Seeing:
  Towards In-hand Dexterity through Touch}.
\newblock In \emph{Proc. Robotics: Science and Systems (RSS)}, 2023.

\bibitem[Yuan et~al.(2026)Yuan, Dong, Liu, and Zhao]{yuan2026fastwam}
Tianyuan Yuan, Zibin Dong, Yicheng Liu, and Hang Zhao.
\newblock \href{https://arxiv.org/abs/2603.16666}{Fast-WAM: Do World Action
  Models Need Test-time Future Imagination?}
\newblock In \emph{Advances in Neural Information Processing Systems
  (NeurIPS)}, 2026.
\newblock Accepted; arXiv:2603.16666.

\bibitem[Zheng et~al.(2025)Zheng, Wang, Reed, et~al.]{zheng2025flare}
Ruijie Zheng, Jing Wang, Scott Reed, et~al.
\newblock \href{https://arxiv.org/abs/2505.15659}{FLARE: Robot Learning with
  Implicit World Modeling}.
\newblock In \emph{Proc. Conf. Robot Learning (CoRL)}, 2025.

\end{thebibliography}

\end{document}